\documentclass[letterpaper]{article}  %
\usepackage{aaai2027}     %
\usepackage[hyphens]{url}             %
\usepackage{graphicx}                 %
\usepackage{natbib}                   %
\usepackage{caption}                  %
\usepackage{booktabs}
\usepackage{amsmath,amsfonts}
\usepackage{array}
\usepackage{tabularx}
\usepackage{textcomp}
\usepackage{amssymb}
\usepackage{multirow}
\newcommand{\topresult}[1]{{\textbf{#1}}}
\newcommand{\secondresult}[1]{{\underline{#1}}}
\usepackage[table,dvipsnames]{xcolor}
\colorlet{groupbg}{gray!8}
\newcommand{\highlightrowlight}{\rowcolor{gray!10}}
\newcommand{\highlightrow}{\rowcolor{gray!15}}
\newcommand{\highlightrowdark}{\rowcolor{gray!20}}
\usepackage{makecell}

\begin{document}

\title{Spatially Balanced Supervision via Quality-Aware Positive Selection \\ for Visual Tracking}

\author{
    Guotian~Zeng\textsuperscript{\rm 1,\rm 2},
    Yuqing~Huang\textsuperscript{\rm 3},
    Xin~Li\textsuperscript{\rm 2,\rm 4}\corresponding,
    Si~Wu\textsuperscript{\rm 1},
    Yong~Xu\textsuperscript{\rm 1}
}
\affiliations{
    \textsuperscript{\rm 1}South China University of Technology, Guangzhou, China\\
    \textsuperscript{\rm 2}Pengcheng Laboratory, Shenzhen, China\\
    \textsuperscript{\rm 3}Nanyang Technological University, Singapore\\
    \textsuperscript{\rm 4}Pazhou Lab (Huangpu), Guangzhou, China
}

\maketitle

\begin{abstract}
    Recent visual object trackers achieve high accuracy across diverse scenarios, but they usually require tens of millions of template--search pairs over long training phases.
    Most trackers evaluate the box-regression loss at a single location per search frame, even though the prediction head decodes a box at every location. 
    Consequently, the regression gradient is dominated by this single location and can become noisy under occlusion or background clutter.
    While dense supervision mitigates this by assigning multiple positives per frame, including low-quality candidates misleads optimization and undermines this advantage.
    To address this challenge, we propose \textbf{Spatially Balanced Supervision (SBS)}, a training strategy that balances spatial coverage and localization quality by reformulating box-regression supervision from a fixed positive location to a dynamically constructed, quality-aware positive set.
    SBS consists of three mechanisms: \emph{diversified spatial supervision (DSS)} generates spatially diverse predictions; \emph{adaptive quality gating (AQG)} constructs a quality-aware positive set using decoded-box IoU and a threshold dynamically calibrated by candidate statistics and training progress; and \emph{hard region reweighting (HRR)} emphasizes the most challenging instances for regression.
    We build SBSTrack by incorporating SBS into SUTrack and evaluate three model scales on eight benchmarks covering RGB, language, thermal, and event tracking.
    Trained on $6$M template--search pairs, one-third the schedule of state-of-the-art methods like OSTrack, SBSTrack-L achieves $75.1$ AUC on LaSOT and $70.2$ AUC on TNL2K while reducing wall-clock training time by up to $66\%$. We also integrate SBS into OSTrack and SUTrack, with larger improvements under short schedules. Code is available at \url{https://github.com/RelayZ/SBSTrack}.\looseness=-1
\end{abstract}

\section{Introduction}

Visual object tracking aims to localize a target of interest throughout a video sequence, given its initial state in the first frame~\citep{citetracker,matrack,rtracker,loratv2,interactivetrack}. 
Despite continuous advancements, optimizing transformer-based trackers remains computationally expensive, and achieving state-of-the-art accuracy often requires tens of millions of training pairs and protracted training schedules~\citep{ostrack,sutrack,mcitrack,artrackv2,lorat}.
One significant factor behind this cost is training supervision, which dictates how efficiently each search frame promotes convergence.
\begin{figure}[!t]
    \centering
    \includegraphics[width=0.92\columnwidth]{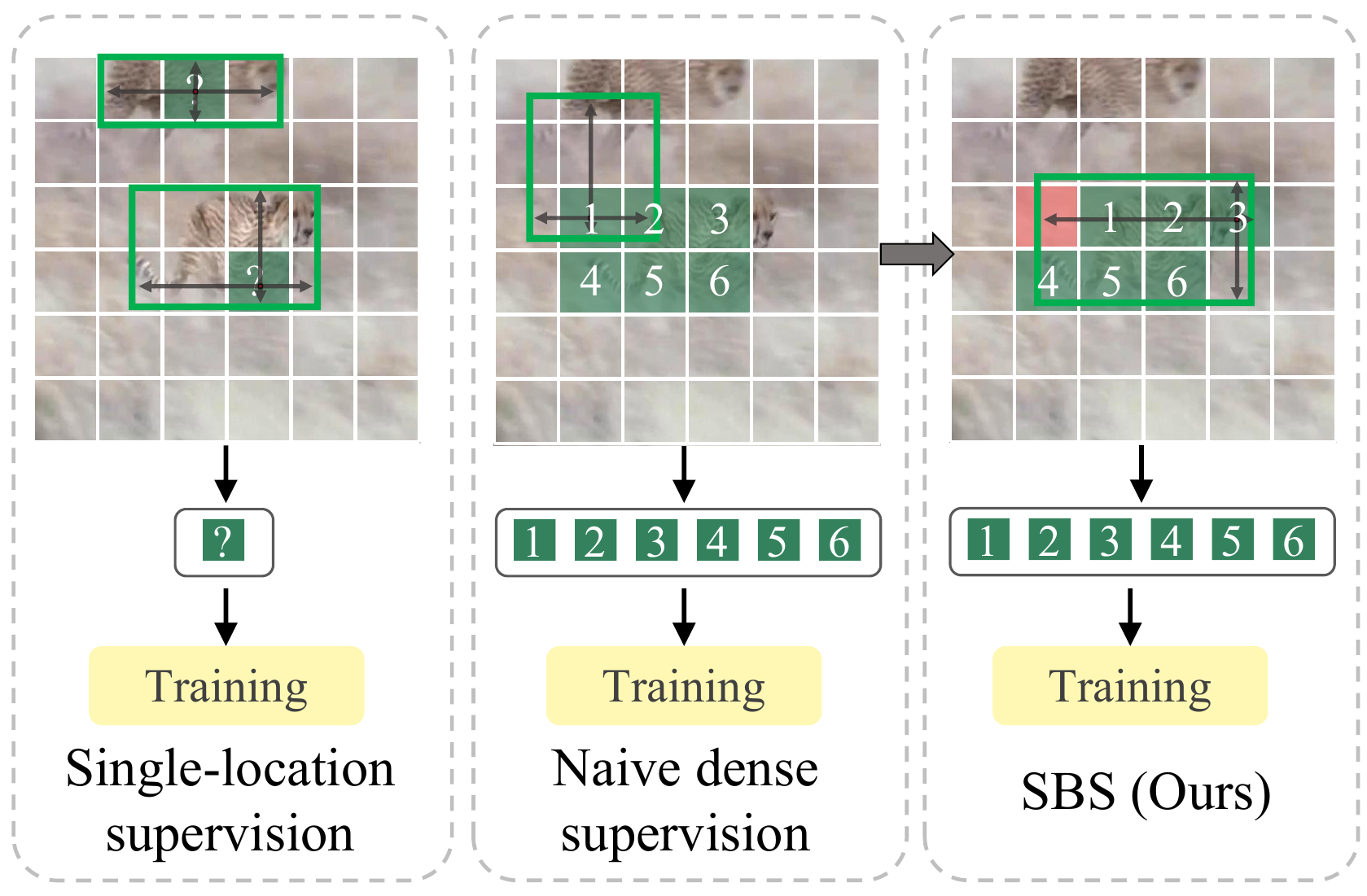}\\[0.35pt]
    {\small\bfseries (a) Positive assignment}\\[-7.5pt]
    \textcolor{black!45}{\leavevmode\leaders\hbox{\rule{4pt}{0.4pt}\hspace{3pt}}\hfill\kern0pt}\\[2pt]
    \includegraphics[width=\columnwidth]{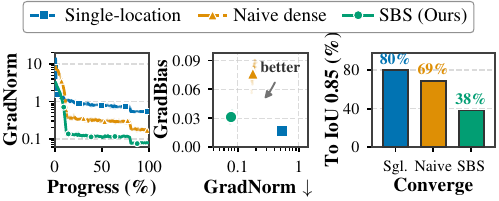}\\[0.35pt]
    {\small\bfseries (b) Gradient statistics}
    \caption{Comparison of single-location supervision, naive dense supervision, and SBS. (a) Spatial distribution of box-regression supervision. (b) OSTrack prediction-head gradient statistics: GradNorm over training (left), GradNorm versus GradBias, both averaged over the final $20\%$ of training epochs (middle), and training needed to reach a positive IoU of $0.85$ (right). Sgl. denotes single-location supervision.\looseness=-1}
    \label{fig:motivation}
\end{figure}
As illustrated in the left branch of Figure~\ref{fig:motivation}(a), leading trackers such as OSTrack, MixFormerV2, and SUTrack~\citep{ostrack,mixformerv2,sutrack} compute the regression loss from merely one positive coordinate per search image.
Consequently, although the head decodes a box at every location, only that one location is supervised in each search frame. When its prediction is poorly localized under occlusion or background clutter, the regression gradient is noisy and more iterations are needed before the model stabilizes~\citep{bottou2018optimization}.\looseness=-1

To enrich supervisory signals, prior research generally follows two trajectories. \emph{Multi-frame methods}~\citep{fu2021stmtrack,cai2024hiptrack,mcitrack,dtptrack} incorporate temporal context from historical frames, though this necessitates expanded input sequences and increased processing overhead for the encoder.
Conversely, \emph{dense-supervision methods}~\citep{siameserpn,siamrcnn,ma2020rpt,rtrack} operate on a single search frame and treat many locations as \emph{regression positives}, i.e., locations supervised by the box-regression loss, as shown in the center branch of Figure~\ref{fig:motivation}(a).
Using multiple positives broadens spatial coverage and reduces the dependence on any single supervised location.
However, existing selection rules---such as uniform anchor sampling~\citep{siameserpn,dasiameserpn} or spatial thresholds~\citep{ma2020rpt}---select positives mainly by their positions rather than the quality of the decoded boxes. Such rules may include candidates that are close to the target center but poorly aligned with the target. 
Dense supervision faces two competing requirements: the positive set should cover diverse target regions, yet each selected candidate should have sufficient localization quality. 
The central question is how to broaden spatial coverage without introducing poorly localized regression positives. We refer to this conflict as the \emph{spatial coverage--localization quality trade-off}. Figure~\ref{fig:motivation}(b) shows the two effects over training: single-location supervision keeps GradBias low but its gradient norm high, whereas naive dense supervision reverses both.\looseness=-1

We empirically analyze this tension with two gradient statistics in Figure~\ref{fig:motivation}(b), measured under a $6$M-pair OSTrack training schedule.
GradNorm is the Euclidean norm of the gradient and measures the strength of the update signal, while GradBias is the absolute value of the \emph{signed} mean gradient entry normalized by the mean magnitude, and measures the asymmetry of the update direction. 
Naive dense supervision reduces GradNorm by averaging over multiple locations, but it raises GradBias by a factor of $4.6$, indicating that poor-quality candidates push the update consistently in one direction. 
\looseness=-1

This statistical stability suggests that the localization quality of positive candidates is as important as their quantity in dense supervision.
To resolve this magnitude--bias bottleneck, we propose \textbf{Spatially Balanced Supervision (SBS)}. SBS balances spatial coverage and localization quality by filtering candidates according to decoded-box IoU, attaining the smallest GradNorm while keeping GradBias well below naive dense supervision. 
The resulting optimization stability translates into faster convergence.
As shown in the right panel of Figure~\ref{fig:motivation}(b), SBS attains a positive IoU of $0.85$ utilizing merely $38\%$ of the training schedule, whereas single-location and naive dense supervision require $80\%$ and $69\%$, respectively. 
This accelerated convergence indicates that curating training positives according to localization quality improves optimization efficiency, particularly under constrained training schedules.\looseness=-1

Specifically, SBS addresses this trade-off by constructing the reliable positive set after candidate decoding. 
It consists of three components:
\emph{Diversified spatial supervision (DSS)} decodes one box candidate at every spatial location, yielding a dense set of candidates over the search region.
\emph{Adaptive quality gating (AQG)} then constructs the positive set according to decoded-box IoU, using a threshold derived from training progress and candidate-quality statistics.
Finally, \emph{hard region reweighting (HRR)} retains difficult candidates from this selected set for regression. 
Together, AQG and HRR perform this post-decoding positive construction strictly during training.
The training-only formulation allows SBS to be easily integrated into different trackers without changing the host encoder.
We build \textbf{SBSTrack} by incorporating SBS into SUTrack at three model scales and further evaluate SBS on OSTrack~\cite{ostrack}. With only $6$M template--search pairs---one third of the schedule used by host trackers---SBSTrack achieves competitive results across eight benchmarks.
It reaches comparable performance in $100$ rather than $300$ epochs, reducing the wall-clock training time by up to $66\%$ without enlarging the labeled dataset or the host encoder.\looseness=-1

Our main contributions are summarized as follows:
\begin{itemize}
\item We systematically analyze regression positive selection in dense tracking supervision and identify a spatial coverage--localization quality trade-off in positive-set construction. 
\item We propose SBS, a novel strategy that balances spatial coverage and localization quality by integrating diversified spatial supervision, adaptive quality gating, and hard region reweighting.
\item We evaluate SBSTrack on eight benchmarks and integrate SBS into OSTrack and SUTrack, showing consistent gains under matched short training schedules.
\end{itemize}

\begin{figure*}[t]
    \centering
    \includegraphics[width=\textwidth]{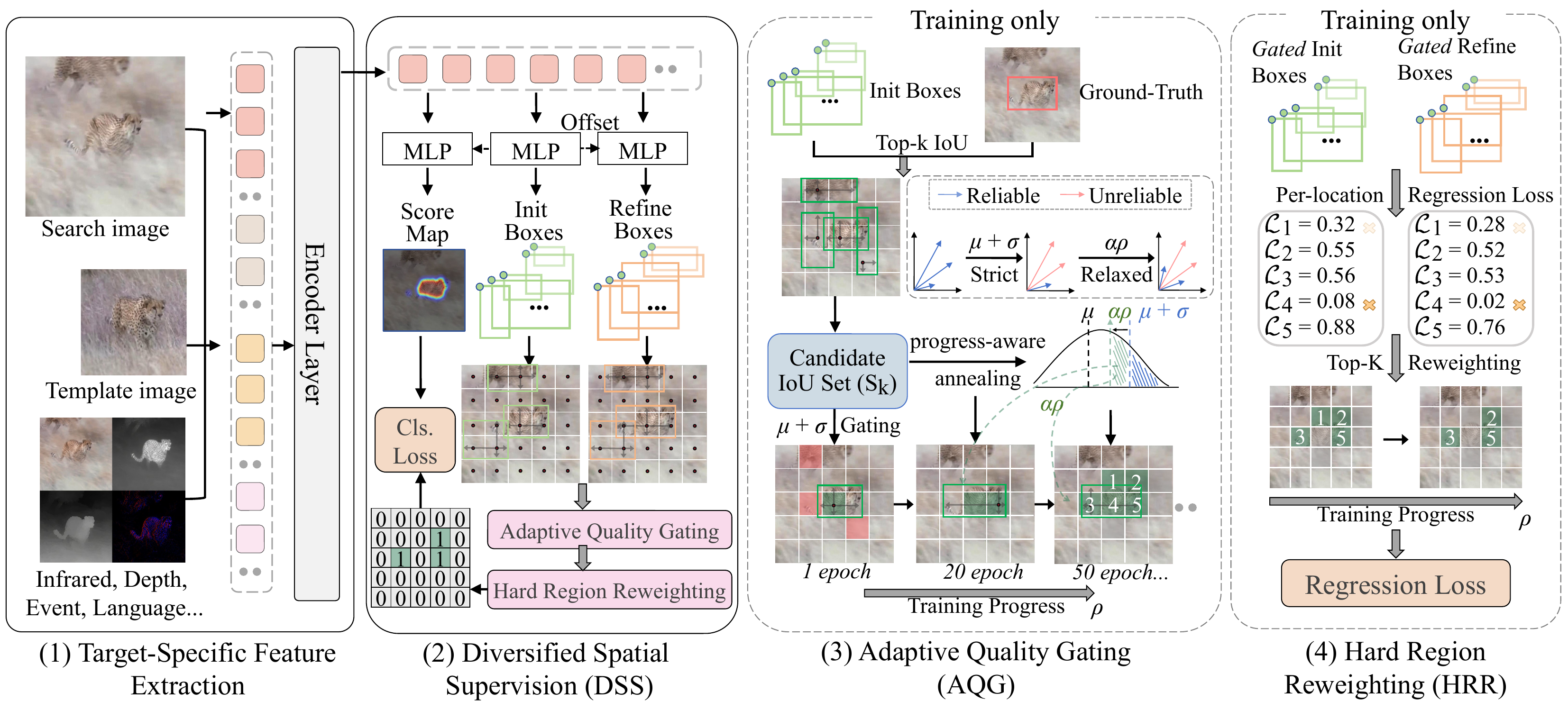}
    \caption{Overview of SBSTrack. The host tracker extracts target-specific features and generates dense box candidates through the prediction head. During training, DSS constructs spatially diverse regression positives, AQG selects candidates according to decoded-box quality, and HRR reweights hard positives for regression.}
    \label{fig:framework}
\end{figure*}

\section{Related Work}
\label{sec:related_work}
\noindent\textbf{Single-Location Supervision in Tracking.}
Most modern trackers use a single positive location for box regression in each search frame. Corner-based methods such as STARK~\citep{stark} build on CornerNet~\citep{cornernet}, whereas center-based trackers such as OSTrack~\citep{ostrack}, LiteTrack~\citep{litetrack}, and SUTrack~\citep{sutrack} decode the final box from the location with the highest target response. Although these methods produce dense classification maps, their regression supervision is restricted to only one target location. This design overlooks other spatial locations that may yield accurate boxes and makes training sensitive to the selected response peak, especially when the target center is ambiguous or affected by distractors. To address this limitation, SBSTrack introduces SBS, which decodes dense box candidates and selects positives according to their localization quality. The selected candidates jointly define the classification labels and regression supervision.
\looseness=-1

\noindent\textbf{Naive Dense Supervision in Tracking.}
Dense tracking supervision has been explored in both anchor-based and anchor-free frameworks. SiamRPN~\citep{siameserpn} and DaSiamRPN~\citep{dasiameserpn} generate multiple regression candidates with anchors, while SiamCAR~\citep{siamcar}, SiamBAN~\citep{siamban}, and SiamFC++~\citep{siamfcpp} assign dense supervision over spatial locations. However, these methods determine regression positives before box decoding using spatial rules, such as anchor overlap or target-region constraints, which may include locations that produce poorly aligned boxes. SBS instead selects positives after decoding and ranks candidates according to their predicted box quality.
Its statistics-based assignment is related to ATSS, PAA, and OTA in dense detection~\citep{atss,paa,ota}, which derive thresholds from candidate statistics but keep the criteria fixed during training, and to DAL~\citep{dal}, which combines the IoU of an anchor before and after regression. In contrast, SBS adapts the quality threshold with training progress. Unlike loss reweighting methods~\citep{ghm,gfl,vfnet}, which modify the contribution of predefined positives, SBS changes the composition of the positive set itself.
\looseness=-1

\noindent\textbf{Training Efficiency.}
Active learning~\citep{ren2021survey}, curriculum learning~\citep{wang2021survey}, and dataset pruning~\citep{yang2022dataset} improve training efficiency by reducing redundant samples or prioritizing more informative examples during training. These strategies mainly operate at the dataset level by controlling which samples participate in optimization. In contrast, SBS does not modify the sampled frames or labeled dataset; instead, it improves supervision efficiency by selecting regression positives according to their localization quality within each search frame. 
\looseness=-1

\section{Method}
\label{sec:method}

\subsection{Overall Architecture}
\label{sec:overview}
As shown in Figure~\ref{fig:framework}, we build \textbf{SBSTrack} by incorporating SBS into the one-stream SUTrack architecture~\citep{sutrack}. We retain its unified encoder and multimodal input pipeline, while replacing the original center-based prediction head with the DSS-based dense candidate prediction module. AQG and HRR are further introduced as training-only modules to select candidates according to decoded-box quality and reweight hard candidates for supervision.\looseness=-1

Given a template patch $z\in\mathbb{R}^{3\times H_z\times W_z}$ and a search region $x\in\mathbb{R}^{3\times H_x\times W_x}$, a shared patch-embedding layer maps them into token sequences $\mathbf{T}_z\in\mathbb{R}^{N_z\times D}$ and $\mathbf{T}_x\in\mathbb{R}^{N_x\times D}$, where $N_z=H_zW_z/P^2$ and $N_x=H_xW_x/P^2$ for patch size $P$. The concatenated tokens are processed jointly by the host encoder $\Phi_\theta$~\citep{ostrack}:
\begin{equation}
\mathcal{F} = \Phi_\theta\bigl([\mathbf{T}_z;\mathbf{T}_x]\bigr)_x
\in\mathbb{R}^{H\times W\times D},
\label{eq:encoder}
\end{equation}
where the subscript $x$ denotes the search tokens, reshaped into a feature map. 
Infrared, depth, and event inputs are mapped by the multimodal patch embedding inherited from SUTrack, while language prompts are processed by its text encoder, as in other language-guided localization tasks such as reasoning segmentation~\citep{lu2026coprs,lu2026segcompass} and high-resolution visual search~\citep{li2026cvsearch}. 
All inputs are converted into the same target-conditioned search representation $\mathcal{F}$.\looseness=-1

Given the target-specific representation $\mathcal{F}$, SBSTrack generates dense candidates and constructs their supervision through three successive stages.
First, diversified spatial supervision (DSS) generates a dense set of box candidates from different spatial locations. 
Second, adaptive quality gating (AQG) selects regression positives based on the localization quality of candidate boxes. 
Finally, hard region reweighting (HRR) retains the difficult positives during training. 
The selected positives also define the candidate-classification labels. 
Together, DSS broadens spatial coverage, while AQG selects candidates according to localization quality and HRR mines hard positives to form SBS.
Meanwhile, DSS is used in both training and inference, while AQG and HRR are activated only during training to construct the supervision targets.\looseness=-1

\subsection{Diversified Spatial Supervision (DSS)}
\label{sec:dss}

DSS expands supervision coverage by generating spatially diverse candidates from dense prediction locations. Dense supervision requires sufficient spatial coverage to reduce the dependence on a single location, while excessive expansion may introduce poorly localized candidates.
Following the point-set representation of RepPoints~\citep{yang2019reppoints}, we decode a box candidate at each spatial location of $\mathcal{F}$, producing a dense set of $N=HW$ candidates for each search frame. The head predicts an initial box representation and a refinement offset:
\begin{equation}
\mathcal{B}_{\mathrm{refine}}
=
\operatorname{Decode}
(\mathcal{B}_{\mathrm{init}}+\mathcal{O}_{\mathrm{offset}}).
\end{equation}
A learnable decoder produces initial boxes $\mathcal{B}_{\mathrm{init}}$ and refined boxes $\mathcal{B}_{\mathrm{refine}}\in\mathbb{R}^{N\times4}$.\looseness=-1

The dense head provides spatially diverse hypotheses around the target, while the quality gate selects positives according to decoded-box IoU. Restricting the selected set to the center candidate recovers center-only supervision under the same dense prediction head.
\looseness=-1

\subsection{Adaptive Quality Gating (AQG)}
\label{sec:gradient_aware}
AQG constructs a quality-aware positive set according to the localization quality of decoded initial candidate boxes. Dense candidates provide broader spatial coverage, but candidates with inaccurate localization can introduce noisy supervision.
Let $\mathcal{G}$ denote the ground-truth box and $q_i=\operatorname{IoU}(b_i,\mathcal{G})$ denote the localization quality of a candidate box $b_i\in\mathcal{B}_{\mathrm{init}}$. 
Candidates are ranked by $q_i$ rather than by their distance to the target center, avoiding the selection of a poorly localized box solely because its spatial location is close to the center.\looseness=-1

Because candidate quality improves during training, one fixed threshold is not suitable throughout optimization. Let $k'=\min(k,N)$. We first retain the top-$k'$ candidates by $q_i$ as $\mathcal{S}_k$ and define the quality threshold as:
\begin{equation}
\tau = \mu_{\mathcal{S}_k}+\sigma_{\mathcal{S}_k}-\alpha\rho,
\label{eq:threshold}
\end{equation}
where $\mu_{\mathcal{S}_k}$ and $\sigma_{\mathcal{S}_k}$ are the mean and standard deviation of the qualities in $\mathcal{S}_k$, $\rho\in[0,1]$ is the normalized training progress, and $\alpha=0.3$. Following ATSS~\citep{atss}, the threshold uses the mean and standard deviation of the retained candidate qualities. During training, the candidate budget is gradually reduced and the progress term offsets the threshold by $\alpha\rho$. Together, we gradually remove low-quality candidates while retaining enough positives for regression.\looseness=-1

We further include the initial-stage candidate whose center is closest to that of $\mathcal{G}$:
\begin{align}
i^\star &= \arg\min_i
\|\operatorname{ctr}(b_i^{\mathrm{init}})-\operatorname{ctr}(\mathcal{G})\|_2,\\
\mathcal{S}_{\mathrm{pos}} &=
\{i\in\mathcal{S}_k:q_i>\tau\}\cup\{i^\star\}.
\end{align}
This rule guarantees at least one positive, and candidates outside $\mathcal{S}_{\mathrm{pos}}$ receive zero regression weight. 
A minimum candidate budget is maintained early in training to avoid overly aggressive filtering when decoded-box qualities are still unstable.
Both regression stages share this set: it is computed once from the initial candidates and then reused to supervise the refined boxes, so a selected location keeps the same role in the two stages.\looseness=-1

We gradually adjust the candidate budget and quality threshold over the training schedule.
A larger $k(\rho)$ is used early in training, when the decoded boxes are still inaccurate. The budget is then reduced as localization improves. At the same time, $\mu_{\mathcal{S}_k}+\sigma_{\mathcal{S}_k}$ follows the retained candidate qualities, while $\alpha\rho$ provides a progress-dependent offset.\looseness=-1

\subsection{Hard Region Reweighting (HRR)}
\label{sec:hrr}
Related to online hard example mining~\citep{ohem}, HRR emphasizes challenging candidates by assigning supervision weights according to their localization difficulty. Although AQG filters poorly localized candidates, the remaining positives still have different optimization difficulties.
For each positive candidate $i$, we combine the initial- and refined-stage localization losses:
\begin{equation}
\ell_i=\sum_{s\in\{\mathrm{init},\mathrm{refine}\}}
\bigl(\lambda_{\mathrm{IoU}}^{s}\mathcal{L}_{\mathrm{IoU},i}^{s}
+\lambda_{\mathrm{L1}}^{s}\mathcal{L}_{\mathrm{L1},i}^{s}\bigr).
\end{equation}
Let $m'=\min(m,|\mathcal{S}_{\mathrm{pos}}|)$. We select the $m'$ positives with the largest localization losses,
\begin{equation}
\mathcal{H}_m=
\operatorname{TopM}_{i\in\mathcal{S}_{\mathrm{pos}}}(\ell_i,m'),
\end{equation}
and assign the binary weight:
\begin{equation}
w_i=\begin{cases}
1, & i\in\mathcal{H}_m,\\
0, & \text{otherwise}.
\end{cases}
\end{equation}
The localization losses $\ell_i$ are used only for ranking, while the binary weights are treated as constants during backpropagation to compute the final localization loss on selected hard positives. 
\looseness=-1

\subsection{Training Objective and Inference}
\noindent\textbf{Training.}
During training, the host encoder extracts the template--search feature $\mathcal{F}$, after which the dense head predicts candidates and the two selection stages construct the quality-aware positive set. The candidate budget $k(\rho)$ and hard-positive budget $m(\rho)$ follow linear schedules shared by all model scales and benchmarks. 
Both budgets start from larger values and decrease linearly during training.
Following OSTrack~\citep{ostrack}, we supervise candidate classification with focal loss~\citep{lin2017focal}. Let $a_i$ be the predicted confidence and $y_i=\mathbf{1}[i\in\mathcal{S}_{\mathrm{pos}}]$. The classification loss is
\begin{equation}
\mathcal{L}_{\mathrm{cls}}=
\frac{1}{N}\sum_{i=1}^{N}\mathcal{L}_{\mathrm{focal}}(a_i,y_i).
\end{equation}
Using the binary weights above, the regression loss at stage $s$ is
\begin{equation}
\mathcal{L}_{\mathrm{reg}}^{s}=
\frac{1}{m'}\sum_{i\in\mathcal{S}_{\mathrm{pos}}}w_i\bigl(
\lambda_{\mathrm{IoU}}^{s}\mathcal{L}_{\mathrm{IoU},i}^{s}
+\lambda_{\mathrm{L1}}^{s}\mathcal{L}_{\mathrm{L1},i}^{s}\bigr),
\end{equation}
and the complete objective is
\begin{equation}
\label{eq:loss}
\mathcal{L}=\lambda_{\mathrm{cls}}\mathcal{L}_{\mathrm{cls}}
+\sum_{s\in\{\mathrm{init},\mathrm{refine}\}}\mathcal{L}_{\mathrm{reg}}^{s}
+\lambda_{\mathrm{task}}\mathcal{L}_{\mathrm{task}}.
\end{equation}
Here $\mathcal{L}_{\mathrm{IoU}}$ is generalized IoU loss~\citep{rezatofighi2019generalized}, $\mathcal{L}_{\mathrm{L1}}$ is L1 loss, and $\mathcal{L}_{\mathrm{task}}$ is the cross-entropy loss of the task-recognition decoder inherited from SUTrack~\citep{sutrack}. The loss weights are initialized as $\lambda_{\mathrm{cls}}=1$, $\lambda_{\mathrm{L1}}^{s}=1$, and $\lambda_{\mathrm{IoU}}^{s}=2$, while $\lambda_{\mathrm{task}}$ is fixed at $0.001$.\looseness=-1

\noindent\textbf{Inference.}
At inference, the dense prediction head produces $\mathcal{B}_{\mathrm{init}}$, $\mathcal{B}_{\mathrm{refine}}$, and the confidence scores $\mathcal{S}_{\mathrm{pred}}$ in one forward pass. 
AQG and HRR are activated only during training, while SBSTrack outputs the refined candidate with the highest score during inference.\looseness=-1

\section{Experiments}

\subsection{Implementation Details}\label{sec:implementation_details}
SBSTrack is implemented in PyTorch~2.6 (Python~3.10) and trained on two NVIDIA RTX~5090 GPUs.\looseness=-1

\noindent\textbf{Model.}
We use three model sizes, summarized in Table~\ref{tab:model_complexity}. 
SBSTrack-T combines the proposed SBS with a HiViT-T encoder at a $256\!\times\!256$ search resolution and $128\!\times\!128$ template resolution; SBSTrack-B uses HiViT-B at the same resolution; and SBSTrack-L uses HiViT-L at $384\!\times\!384$ search and $192\!\times\!192$ template resolution. 
All encoders are initialized with Fast-iTPN~\cite{fastitpn} pre-trained parameters.
All three models retain the multimodal patch-embedding processing pipeline, language encoder, and task-recognition decoder of SUTrack~\citep{sutrack}. 
The shared task decoder supports RGB, language, depth, event, and thermal tracking. \looseness=-1

\begin{table}[t]
    \centering
    \small
    \setlength{\tabcolsep}{3pt}
    \begin{tabular}{@{}l c c c r r r@{}}
        \toprule[1pt]
        Model & Encoder & Template & Search & Params & MACs & FPS \\
        & & Res. & Res. & (M) & (G) & \\
        \midrule
        SBSTrack-T & HiViT-T & $128^2$ & $256^2$ & 46  & 13  & 83 \\
        SBSTrack-B & HiViT-B & $128^2$ & $256^2$ & 94  & 36  & 51 \\
        SBSTrack-L & HiViT-L & $192^2$ & $384^2$ & 250 & 225 & 37 \\
        \bottomrule[1pt]
    \end{tabular}
    \caption{Model specifications and computational cost. FPS is measured on a single RTX~5090 GPU.}
    \label{tab:model_complexity}
\end{table}

\noindent\textbf{Training.}
We follow the training configuration of the host tracker, including grayscale conversion, horizontal flipping, and brightness jittering as data augmentations. Each model is trained for $100$ epochs with $60{,}000$ template--search pairs per epoch, resulting in a total budget of $6$M pairs, which is one third of the $18$M pairs used by the standard $300$-epoch schedule.
All models are trained with AdamW~\citep{adamw} under mixed precision, using a weight decay of $10^{-4}$ and gradient clipping with a maximum norm of $0.1$. The batch size and base learning rate are adjusted according to model scale: SBSTrack-T, -B, and -L use batch sizes of $160$, $80$, and $16$, with learning rates of $5\times10^{-4}$, $2.5\times10^{-4}$, and $1\times10^{-4}$, respectively. The encoder learning rate is set to one tenth of the base rate, the language encoder is frozen, and the learning rate is decayed by a factor of ten at epoch $80$.\looseness=-1

\begin{table}[t]
    \centering
    \small
    \setlength{\tabcolsep}{1.1pt}
    \begin{tabular}{lcccccc}
    \toprule[1pt]
    \multirow{2}{*}{Method} & \multirow{2}{*}{Year} & Training & VisEvent & LasHeR & \multicolumn{2}{c}{RGBT234} \\
    \cmidrule(lr){6-7}
     & & Pairs (M)$\downarrow$ & AUC$\uparrow$ & AUC$\uparrow$ & MSR$\uparrow$ & MPR$\uparrow$ \\
    \midrule
    ViPT & \citeyear{vipt} & 21.6$^\dagger$ & 59.2 & 52.5 & 61.7 & 83.5 \\
    SDSTrack & \citeyear{sdstrack} & 21.6$^\dagger$ & 59.7 & 53.1 & 62.5 & 84.8 \\
    OneTracker & \citeyear{onetracker} & 21.6$^\dagger$ & 60.8 & 53.8 & 64.2 & 85.7 \\
    SeqTrackv2-B & \citeyear{seqtrackv2} & 44.4$^\dagger$ & 61.2 & 55.8 & 64.7 & 88.0 \\
    APTrack & \citeyear{aptrack} & 19$^\dagger$ & 61.8 & 58.9 & 67.2 & 90.6 \\
    XTrack-B & \citeyear{xtrack} & 22.7$^\dagger$ & 60.9 & 55.7 & 64.9 & 87.4 \\
    STTrack & \citeyear{sttrack} & 19$^\dagger$ & 61.9 & 60.3 & 66.7 & 89.8 \\
    SUTrack-B & \citeyear{sutrack} & 18 & 62.7 & 59.9 & 69.5 & 92.2 \\
    SUTrack-L384 & \citeyear{sutrack} & 18 & \secondresult{63.8} & \secondresult{61.9} & 70.3 & \secondresult{93.7} \\
    SEATrack & \citeyear{seatrack} & 21.6$^\dagger$ & 60.3 & 57.3 & 63.9 & 87.8 \\
    UETrack-B & \citeyear{uetrack} & 50 & 59.2 & 55.5 & 64.2 & 86.7 \\
    \midrule
    \highlightrowlight
    \textbf{SBSTrack-T} & Ours & \textbf{6} & 60.7 & 55.5 & 66.3 & 88.2 \\
    \highlightrow
    \textbf{SBSTrack-B} & Ours & \textbf{6} & 62.5 & 60.2 & \secondresult{70.8} & 92.8 \\
    \highlightrowdark
    \textbf{SBSTrack-L} & Ours & \textbf{6} & \topresult{65.3} & \topresult{64.2} & \topresult{72.5} & \topresult{95.5} \\
    \bottomrule[1pt]
    \end{tabular}
    \caption{Comparison on VisEvent, LasHeR, and RGBT234. Methods marked with $^\dagger$ use pretrained tracking data; the best and second-best results are shown in \topresult{bold} and \secondresult{underline}.}
    \label{tab:mm_on_visevent_lasher_rgbt}
\end{table}

\noindent\textbf{Inference.}
We apply a Hann-window penalty to encode spatial priors, following common practice~\citep{transt}.
Among the refined candidates, we select the one with the highest classification score as the final output.\looseness=-1

\begin{table*}[t]
    \centering
    \small\setlength{\tabcolsep}{7.6pt}
    \begin{tabular}{l c c cc cc cc c c}
    \toprule[1pt]
    \multirow{2}{*}{Method} & \multirow{2}{*}{Year} & Training Pairs & \multicolumn{2}{c}{LaSOT} & \multicolumn{2}{c}{LaSOT\textsubscript{ext}} & \multicolumn{2}{c}{TrackingNet} & TNL2K & UAV123 \\
    \cmidrule(lr){4-5} \cmidrule(lr){6-7} \cmidrule(lr){8-9}
        & & ($\times10^6$)$\downarrow$ & AUC$\uparrow$ & P\textsubscript{norm}$\uparrow$ & AUC$\uparrow$ & P\textsubscript{norm}$\uparrow$ & AUC$\uparrow$ & P\textsubscript{norm}$\uparrow$ & AUC$\uparrow$ & AUC$\uparrow$ \\
    \midrule
    TransT & \citeyear{transt} & 38 & 64.9 & 73.8 & \textemdash{} & \textemdash{} & 81.4 & 86.7 & 51.0 & 69.1 \\
    OSTrack-B256 & \citeyear{ostrack} & 18 & 69.1 & 78.7 & 47.4 & 57.3 & 83.1 & 87.8 & 54.3 & 68.3 \\
    OSTrack-B384 & \citeyear{ostrack} & 18 & 71.1 & 81.1 & 50.5 & 61.3 & 83.9 & 88.5 & 55.9 & 70.7 \\
    SwinTrack-384 & \citeyear{swintrack} & 39 & 71.3 & \textemdash{} & 49.1 & \textemdash{} & 84.0 & \textemdash{} & 55.9 & 70.5 \\
    CiteTracker & \citeyear{citetracker} & 18 & 69.7 & 78.6 & \textemdash{} & \textemdash{} & 84.5 & 89.0 & 59.6 & \textemdash{} \\
    DropTrack-B384 & \citeyear{wu2023dropmae} & 18 & 71.8 & 81.8 & 52.7 & 63.9 & 84.1 & 88.9 & 56.9 & \textemdash{} \\
    MixFormerV2-B & \citeyear{mixformerv2} & 30 & 70.6 & 80.8 & 50.6 & \textemdash{} & 83.4 & 88.1 & 57.4 & 69.9 \\
    ARTrackV2-256 & \citeyear{artrackv2} & 16.2 & 71.6 & 80.2 & 50.8 & 61.9 & 84.9 & 89.3 & 59.2 & 69.9 \\
    LoRAT-B-224 & \citeyear{lorat} & 22.2 & 71.7 & 80.9 & 50.3 & 61.6 & 83.5 & 87.9 & 58.8 & \topresult{72.6} \\
    MCITrack & \citeyear{mcitrack} & 18 & 71.7 & 81.5 & 51.6 & 62.7 & 84.8 & 89.4 & 59.4 & 69.9 \\
    SUTrack-B224 & \citeyear{sutrack} & 18 & 73.2 & \secondresult{83.4} & 53.1 & 64.2 & 85.7 & \secondresult{90.3} & 65.0 & 71.7 \\
    UTPTrack-O384 & \citeyear{utptrack} & 18 & 70.7 & 80.6 & 49.4 & 59.8 & 84.0 & 88.7 & \textemdash{} & \textemdash{} \\
    UETrack-B & \citeyear{uetrack} & 50 & 69.2 & 78.4 & 48.4 & 59.0 & 82.7 & 87.4 & 58.0 & \textemdash{} \\
    \midrule
    \highlightrowlight
    \textbf{SBSTrack-T} & Ours & 6 & 69.9 & 79.2 & 51.4 & 62.4 & 83.3 & 87.8 & 64.1 & 70.7 \\
    \highlightrow
    \textbf{SBSTrack-B} & Ours & 6 & \secondresult{73.3} & 83.3 & \secondresult{53.8} & \secondresult{64.7} & \secondresult{85.8} & \secondresult{90.3} & \secondresult{67.1} & 71.5 \\
    \highlightrowdark
    \textbf{SBSTrack-L} & Ours & 6 & \topresult{75.1} & \topresult{84.5} & \topresult{54.3} & \topresult{65.0} & \topresult{87.4} & \topresult{91.8} & \topresult{70.2} & \secondresult{72.1} \\
    \bottomrule[1pt]
    \end{tabular}
    \caption{Comparison on five RGB and language benchmarks. The best and second-best results are shown in \topresult{bold} and \secondresult{underline}. \emph{Training Pairs} is the number of template--search pairs processed during training.}
    \label{tab:rgb_on_got_lasot}
\end{table*}

\noindent\textbf{Evaluation.}
We follow the standard protocol of each benchmark and use the official toolkits.
We report success AUC and normalized precision (P\textsubscript{norm}) on LaSOT, LaSOT\textsubscript{ext}, and TrackingNet; AUC on TNL2K, UAV123, VisEvent, and LasHeR; and maximum success and precision rates (MSR/MPR) on RGBT234.\looseness=-1

\subsection{Comparison with State-of-the-Art Trackers}

We compare SBSTrack with recent trackers on eight benchmarks covering RGB, language, thermal, and event tracking. The results are reported in Tables~\ref{tab:mm_on_visevent_lasher_rgbt} and~\ref{tab:rgb_on_got_lasot}.
All SBSTrack variants are trained with $6$M template--search pairs. For the other methods, \emph{Training Pairs} denotes the number of pairs processed by the training schedule, rather than the size of the labeled dataset.
For all methods, this count refers only to the pairs used for tracker training and excludes encoder pre-training.
We then evaluate SBS with fixed host encoders and matched budgets.\looseness=-1

\noindent\textbf{Multimodal benchmarks.} VisEvent~\citep{visevent} combines RGB and event data, while LasHeR~\citep{lasher} and RGBT234~\citep{rgbt234} provide paired RGB and thermal observations. Across these benchmarks, SBSTrack-L obtains $65.3$ AUC, $64.2$ AUC, and $72.5$ MSR, respectively, outperforming SUTrack-L384 on all three with one third of its training pairs. At matched base scale, SBSTrack-B is ahead on LasHeR and RGBT234 and $0.2$ behind on VisEvent.
These results show that SBS also improves training efficiency and tracking performance in multimodal settings.\looseness=-1

\begin{figure}[t]
    \centering
    \includegraphics[width=1\columnwidth]{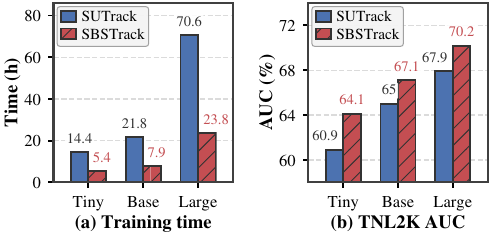}
    \caption{Training time and TNL2K AUC at matched encoder scales. SBSTrack and SUTrack are trained for $100$ and $300$ epochs, respectively, on the same hardware.}
    \label{fig:efficiency}
\end{figure}

\begin{figure}[t]
    \centering
    \includegraphics[width=0.95\linewidth]{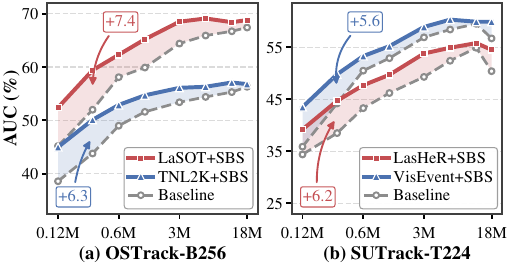}
    \caption{Effect of SBS at different training budgets, given in millions (M) of template--search pairs. (a) OSTrack-B256 on LaSOT and TNL2K. (b) SUTrack-T224 on LasHeR and VisEvent. Solid and dashed lines denote models with and without SBS; shaded regions show the difference.\looseness=-1}
    \label{fig:scaling}
\end{figure}

\noindent\textbf{LaSOT and LaSOT\textsubscript{ext}.}
LaSOT~\citep{lasot} targets long-term tracking with sequences of about $2{,}500$ frames, and LaSOT\textsubscript{ext}~\citep{lasotext} adds $150$ sequences from categories unseen during training.
On LaSOT, SBSTrack-L obtains $75.1$ AUC with $6$M training pairs, while at the matched base scale, SBSTrack-B reaches $73.3$ compared with $73.2$ for SUTrack-B224.
On LaSOT\textsubscript{ext}, SBSTrack-L achieves $54.3$ AUC and $65.0$ normalized precision, showing competitive performance among the compared methods.
\looseness=-1

\noindent\textbf{TrackingNet, TNL2K, and UAV123.} 
TrackingNet~\citep{trackingnet} evaluates large-scale short-term tracking, TNL2K~\citep{tnl2k} emphasizes language-guided tracking, and UAV123~\citep{uav123} focuses on aerial tracking with small targets.
SBSTrack-L obtains $87.4$ AUC and $91.8$ normalized precision on TrackingNet. It also achieves $70.2$ AUC on TNL2K and $72.1$ AUC on UAV123.\looseness=-1

\subsection{Training Efficiency and Generalizability}\label{sec:cross_tracker}

\noindent\textbf{Training efficiency.}
At matched encoder scales, Figure~\ref{fig:efficiency} compares wall-clock training time and the corresponding TNL2K accuracy. The $100$-epoch SBSTrack models outperform the corresponding $300$-epoch SUTrack models while reducing wall-clock training time by over $60\%$. At large scale, SBSTrack-L reaches $70.2$ AUC in $23.8$ hours, whereas SUTrack-L384 obtains $67.9$ AUC after $70.6$ hours.\looseness=-1

\noindent\textbf{Generalizability analysis.}
We apply SBS to OSTrack-B256 and SUTrack-T224 as host trackers while keeping their original encoders.
Within each host tracker, the baseline uses the original head with single-location supervision, whereas the SBS variant uses the DSS head with the proposed positive selection.
Each model is trained with $\{0.12,0.3,0.6,1.2,3,6,12,18\}$M template--search pairs. As shown in Figure~\ref{fig:scaling}, SBS yields larger gains under shorter schedules.
With only $0.3$M pairs (5 epochs), SBS improves OSTrack by $7.4$ AUC on LaSOT.
The gains gradually diminish as the training budget increases, indicating that SBS is particularly effective under limited training budgets.\looseness=-1

\subsection{Ablation Studies}
\label{sec:ablation}
To analyze the effect of each component and different assignment strategies, we conduct the following ablations. Unless stated otherwise, all experiments use SBSTrack-T on LaSOT and LaSOT\textsubscript{ext} with $6\!\times\!10^{6}$ template--search pairs.\looseness=-1

\noindent\textbf{Analysis of supervision formulation.}
Table~\ref{tab:abl_supervision}(a) compares full SBS with three single-factor variants.
In (b), replacing the DSS head with the CenterPredictor head~\citep{ostrack,sutrack} reduces LaSOT\textsubscript{ext} AUC from $51.4$ to $49.0$, demonstrating the benefit of multi-location candidate generation.
Continuous IoU targets in (c) nearly match full SBS on LaSOT but reduce AUC to $50.3$ on LaSOT\textsubscript{ext}, indicating that soft labels cannot replace explicit positive selection.
Removing HRR in (d) further reduces AUC to $49.7$ on LaSOT\textsubscript{ext}, showing that hard-positive emphasis complements AQG.
\looseness=-1

\begin{table}[t]
    \centering
    \small
    \setlength{\tabcolsep}{5.0pt}
    \begin{tabularx}{0.95\columnwidth}{c X c c}
        \toprule[1pt]
        \# & Method & LaSOT$\uparrow$ & LaSOT\textsubscript{ext}$\uparrow$ \\
        \midrule
        \highlightrow
        (a) & SBS (Ours) & 69.9 & 51.4 \\
        (b) & CenterPredictor head & 68.5 & 49.0 \\
        (c) & Continuous soft labels & 69.8 & 50.3 \\
        (d) & w/o HRR & 69.3 & 49.7 \\
        \bottomrule[1pt]
    \end{tabularx}
    \caption{Ablation study of the supervision design.}
    \label{tab:abl_supervision}
\end{table}

\noindent\textbf{Analysis of detection-based assignment.}
With DSS candidates fixed, Table~\ref{tab:abl_detection}(a)--(d) compares AQG with three detection-based assigners: Probabilistic Anchor Assignment (PAA) based on statistical separation, Adaptive Training Sample Selection (ATSS) based on a mean-plus-standard-deviation threshold, and Optimal Transport Assignment (OTA) based on optimal transport~\citep{paa,atss,ota}.
Among them, PAA performs best, whereas OTA remains less effective.
ATSS in (c) retains the mean-plus-standard-deviation criterion of AQG but removes progress adaptation.
AQG improves LaSOT\textsubscript{ext} AUC by $5.0$ points over ATSS, demonstrating the importance of adapting the quality threshold to training progress.
\looseness=-1

\begin{table}[t]
    \centering
    \small
    \setlength{\tabcolsep}{3.75pt}
    \begin{tabularx}{0.95\columnwidth}{c l c c}
        \toprule[1pt]
        \# & Method & LaSOT$\uparrow$ & LaSOT\textsubscript{ext}$\uparrow$ \\
        \midrule
        \highlightrowdark
        (a) & AQG (Ours) & 69.9 & 51.4 \\
        (b) & PAA-based~\citep{paa} & 68.9 & 49.0 \\
        (c) & ATSS-based~\citep{atss} & 66.9 & 46.4 \\
        (d) & OTA-based~\citep{ota} & 66.3 & 47.1 \\
        \bottomrule[1pt]
    \end{tabularx}
    \caption{Comparison with detection-based positive-assignment rules.}
    \label{tab:abl_detection}
\end{table}

\noindent\textbf{Analysis of heuristic assignment.}
As shown in rows (b)--(f) of Table~\ref{tab:abl_heuristic}, we further compare AQG with several heuristic positive-assignment rules.
All variants use the same dense candidates generated by DSS.
Random top-$k$ and distance top-$k$ in (b) and (c) retain dense coverage but ignore decoded-box quality, leading to lower AUC than AQG (e.g., $1.5$ points lower on LaSOT\textsubscript{ext}).
The two-stage rule in (d) further degrades performance, indicating that independently assigning initial and refined candidates may introduce inconsistent supervision.
Fixed IoU thresholding in (e) and center-only supervision in (f) cause larger drops, with center-only reducing LaSOT AUC by $7.0$ points.
Row (f) further separates the effect of the head architecture from the supervision strategy: using the DSS head with single-location supervision reaches only $62.9$ AUC, below the $68.5$ of the CenterPredictor head in Table~\ref{tab:abl_supervision}(b), indicating that the gain mainly comes from dense positive supervision rather than the head design alone.
These results show that dense coverage contributes to the improvement, while selecting candidates according to decoded-box quality is essential for controlling the localization quality of the positive set.
\looseness=-1

\begin{table}[t]
    \centering
    \small
    \setlength{\tabcolsep}{8.5pt}
    \begin{tabularx}{0.95\columnwidth}{c l c c}
        \toprule[1pt]
        \# & Method & LaSOT$\uparrow$ & LaSOT\textsubscript{ext}$\uparrow$ \\
        \midrule
        \highlightrowdark
        (a) & AQG (Ours) & 69.9 & 51.4 \\
        (b) & Random top-$k$ & 69.2 & 49.9 \\
        (c) & Distance top-$k$ & 69.0 & 49.7 \\
        (d) & Two-stage assignment & 68.4 & 48.3 \\
        (e) & MaxIoU threshold & 65.2 & 45.7 \\
        (f) & Center-only & 62.9 & 44.1 \\
        \bottomrule[1pt]
    \end{tabularx}
    \caption{Comparison with heuristic positive-assignment rules.}
    \label{tab:abl_heuristic}
\end{table}

\begin{figure}[t]
    \centering
    \includegraphics[width=1.0\linewidth]{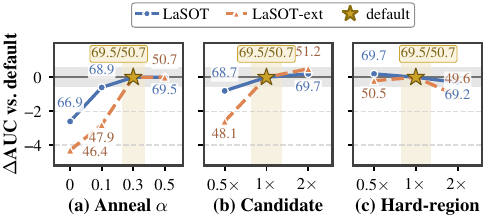}
    \caption{Sensitivity of the AQG and HRR hyperparameters. Markers show absolute AUC; the axis shows the difference relative to the default ($\star$).}
    \label{fig:abl_sensitivity}
\end{figure}

\noindent\textbf{Analysis of AQG and HRR hyperparameters.}
We analyze the sensitivity of the annealing rate, candidate budget, and hard-positive budget in Figure~\ref{fig:abl_sensitivity}. For the annealing rate in (a), removing threshold annealing by setting $\alpha=0$ reduces AUC to $66.9$ on LaSOT and $46.4$ on LaSOT\textsubscript{ext}, whereas $\alpha=0.5$ performs comparably to the default setting. Reducing the candidate budget in (b) causes a larger performance drop, particularly on LaSOT\textsubscript{ext}, while increasing it yields only marginal gains. Moderate variations in the hard-positive budget in (c) have limited effect. These results suggest that the candidate budget primarily determines the spatial coverage of the positive set, whereas the hard-positive budget controls the selection of difficult candidates retained by AQG.\looseness=-1

\section{Conclusion}
In this work, we introduce \emph{Spatially Balanced Supervision (SBS)} for efficient tracker training. SBS addresses the spatial coverage--localization quality trade-off by generating spatially diverse candidates, selecting positives according to decoded-box quality, and retaining difficult positives after quality gating. 
The DSS-based candidate prediction module is used for both training and inference, whereas AQG and HRR are applied only during training to construct quality-aware positive sets.
We build SBSTrack by incorporating SBS into SUTrack, while experiments on OSTrack further demonstrate that SBS generalizes across host trackers.
With $6$M template--search pairs, SBSTrack-L achieves $75.1$ AUC on LaSOT and $70.2$ AUC on TNL2K using one third of the training pairs of common $300$-epoch schedules.\looseness=-1 

\section*{Acknowledgments}
This work was supported in part by the National Natural Science Foundation of China (Grant No.~62476148), the Guangdong Basic and Applied Basic Research Foundation (Grant No.~2024A1515011292), and the GuangDong Basic and Applied Basic Research Foundation (Project No.~2025B1515120012).

\bibliography{reference}

\end{document}